\documentclass[11pt]{article}

\usepackage[T1]{fontenc}
\usepackage[utf8]{inputenc}
\usepackage{lmodern}
\usepackage[a4paper,margin=1in]{geometry}
\usepackage{microtype}
\usepackage{amsmath,amssymb}
\usepackage{booktabs}
\usepackage{tabularx}
\usepackage{multirow}
\usepackage{graphicx}
\usepackage{xcolor}
\usepackage{enumitem}
\usepackage{listings}
\usepackage{upquote}
\usepackage[numbers,sort&compress]{natbib}
\usepackage[colorlinks=true,linkcolor=blue!50!black,citecolor=blue!50!black,urlcolor=blue!50!black]{hyperref}
\usepackage{url}
\usepackage{authblk}

\setlist{itemsep=2pt,topsep=4pt}
\newcommand{\code}[1]{\texttt{#1}}

\title{Read, Act, Check: A Code-Writing Robot Agent with\\Task Knowledge from Human Demonstrations}

\author[1]{Sheng Wang}
\author[1,2]{Yong Yin}
\author[1,3]{Yiyang Yu}
\author[1]{Yanxi Lu}
\author[1]{Guangrui Shen}
\author[1]{Yingzhe Li}
\author[1]{Yuanjun Sun}
\author[4,1,*]{Guanxiong Sun}
\author[1,*]{Qing Yu}
\affil[1]{Termitech}
\affil[2]{Faculty of Information Science and Computing, University of Macau, Macau SAR, China}
\affil[3]{School of Electrical Engineering and Computer Science, The University of Queensland}
\affil[4]{Queen's University Belfast}
\affil[*]{Corresponding authors: \href{mailto:g.sun@qub.ac.uk}{g.sun@qub.ac.uk}, \href{mailto:Felix@termitech.cn}{Felix@termitech.cn}}

\date{Technical Report\\[2pt]December 2026}

\begin{document}
\maketitle

\begin{abstract}
Where should a robot agent get its knowledge of a task? Code-writing language-model agents can already control a mobile manipulator without a trained policy, but the know-how they need for each task is usually written by people or accumulated through the agent's own trial and error. We present TermiAgent-RSI, the agent of our GCWM 1.5 system, which learns this know-how by reading human demonstrations. Read distils teleoperation recordings once, before evaluation, into a long-term knowledge base of text and lets every episode recall the most relevant pages, so that tasks never demonstrated borrow knowledge from related ones. Act supplies a task-agnostic prior about the robot's embodiment, and Check monitors execution through the robot's own proprioception, stopping the code at the first slip or blocked motion. The agent perceives the scene through colour images alone and trains no model parameters. With \code{gpt-6.3-astra}, TermiAgent-RSI achieves 93.2\% on the RoboCasa365 leaderboard, the highest score on the board, 16 points above the next agentic entry and 24 points above the best trained policy, and reaches 93.3\% on the 16 tasks that have no demonstrations. Human demonstrations, read once as text, thus give a code-writing robot agent the task knowledge it needs without any practice in the simulator, a first step towards agents that improve themselves from experience.
\end{abstract}

\section{Introduction}
\label{sec:introduction}

Language models that write code have become a practical way to control robots. Given an instruction, such an agent calls tools for perception and motion, reads the result of each call and decides what to do next, without a policy trained for the task \citep{liang2023code,singh2023progprompt,huang2023voxposer}. What it still needs is the know-how of the task itself. Asked to take a lemon wedge from the fridge and put it in a glass, it must know which door to open, where the glass is likely to stand and how to hold the wedge so that it does not slip out. Pages of such know-how raise success substantially \citep{gao2026hexashell}, but they are typically drafted from the agent's own earlier runs on each task and reviewed by a person, so every new task first needs runs and a review of its own. Where task knowledge comes from therefore decides how far these agents can scale.

Human demonstrations offer a natural answer. Teleoperation recordings are already collected at scale to train robot policies, and each one shows, step by step, how a person solved a task. RoboCasa365 \citep{nasiriany2026robocasa365}, built on RoboCasa \citep{nasiriany2024robocasa}, makes this setting concrete. It evaluates code-writing agents alongside trained policies \citep{black2025pi05,nvidia2025gr00t} on 50 kitchen tasks for a mobile manipulator, of which 34 appear in its pretraining data of human demonstrations and 16 do not. Its leaderboard \citep{robocasa2026leaderboard} holds agentic entries to the conditions of a policy, so that an agent, like a policy, learns about the tasks only from these demonstrations. Turning them into task knowledge poses two challenges. The recordings are streams of images, states and actions that a language model cannot read as they are, and the 16 unseen tasks have no recordings at all, so the agent must also succeed with knowledge that it shares across tasks.

\begin{figure}[t]
\centering
\includegraphics[width=\linewidth]{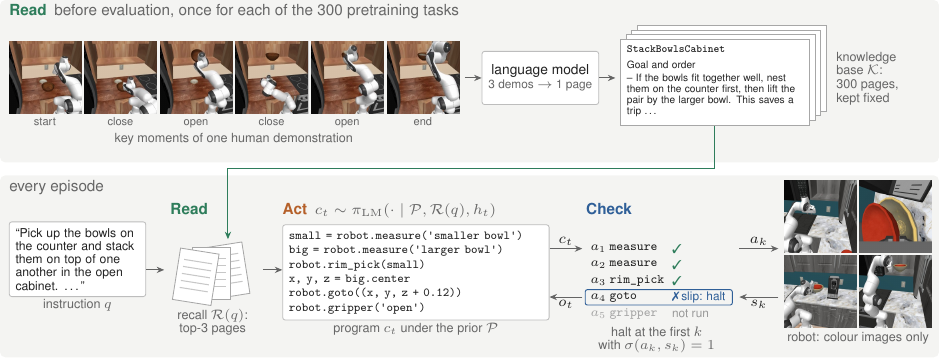}
\caption{Overview of TermiAgent-RSI within GCWM 1.5. Before evaluation, Read builds the long-term knowledge base from human demonstrations. In each episode, Read recalls three pages, Act plans and writes code under a task-agnostic prior, and Check halts the program at the first slip or blocked motion. The frames are the key moments of a demonstration of \code{StackBowlsCabinet} and the agent's own camera views in an episode of the same task, and the program is illustrative.}
\label{fig:overview}
\end{figure}

TermiAgent-RSI is the agent of GCWM 1.5, an embodied agent system driven by goal-conditioned causal world models. GCWM 1.5 combines a memory system, which keeps long-term knowledge across tasks and a dynamic memory of the current scene, with System 2 for planning and causal rollout, System 1 and System 0 for generating and correcting actions, and a data loop that turns executions into new knowledge. The agent evaluated here uses four of its modules, knowledge extraction, the long-term knowledge base, task planning and execution feedback, organised into three parts on top of an open-source robot interface \citep{gao2026hexashell} (Figure~\ref{fig:overview}). Read meets the first challenge by building and recalling long-term memory. Before evaluation, a language model reads the key moments of three demonstrations of each pretraining task, such as the gripper closing or the robot switching from driving to moving its arm, and writes one page of notes per task into the knowledge base, in the vocabulary of the agent's interface. At the start of every episode, Read recalls the pages whose instructions best match the episode's own, so that an unseen task draws on the pretraining tasks that resemble it most. Act and Check meet the second challenge. Act is the planning module, a task-agnostic prior about the robot's embodiment in a single system prompt that teaches the model how to see, move, hold, carry and confirm with this robot and how to divide a task into stages it can verify, together with a closed-loop primitive that turns doors, lids and knobs and grasps the handle again when it slips. Check is the execution-feedback module. As the model's code runs, it inspects every robot call through the robot's own proprioception, halts the code the moment something held slips or a motion is blocked, and shows the model a fresh view before it replans. Throughout, the agent sees the scene only through colour images, from which depth is estimated.

TermiAgent-RSI reaches 93.2\% on the RoboCasa365 leaderboard \citep{robocasa2026leaderboard}, the highest score on the board, with 94.3\% on Atomic-Seen, 91.9\% on Composite-Seen and 93.3\% on Composite-Unseen. It leads the next agentic entry by 16 points and the best trained policy by 24, and its score on the unseen tasks, which have no demonstrations, is close to its score on the seen ones. Validation checks show where this comes from. Without the notes, the number of successful seen tasks fell from 29 to 22 of 34, and when each task's own page was withheld, so that only pages of related tasks remained, it still reached 27, the situation that every unseen task is in.

TermiAgent-RSI differs from earlier agents in where its skills, feedback and knowledge come from. SayCan \citep{ahn2022saycan} grounds a language model's plan in learned skills, and recent RoboCasa365 agents pair a language model with trained policies \citep{pieri2026plami,wei2026scale}, whereas TermiAgent-RSI needs no trained policy. Inner Monologue \citep{huang2022innermonologue} feeds success detection and scene descriptions back to a planner after each skill, whereas Check intervenes inside a single program, at the very call where the robot's own state shows that something went wrong. Language agents commonly carry knowledge as text, from reflections on failed trials \citep{shinn2023reflexion}, insights from experience \citep{zhao2024expel}, libraries of code skills \citep{wang2023voyager}, a user's corrections \citep{zha2024droc} or retrieved passages \citep{lewis2020rag}, but this text comes from the agent's own interaction or from a user. Demo2Code \citep{wang2023demo2code} turns demonstrations of a task into code for that same task. TermiAgent-RSI instead reads human demonstrations once, across 300 pretraining tasks, and carries what it reads over to tasks that have never been demonstrated.

This report makes three contributions. It shows that human teleoperation recordings, turned into text once, can give a code-writing agent its task knowledge, and that this knowledge carries over to tasks that were never demonstrated. It introduces a task-agnostic embodiment prior and proprioceptive execution monitoring, which let a single agent serve all 50 tasks without any task-specific code. With these parts, TermiAgent-RSI achieves the highest score on the RoboCasa365 leaderboard.

\section{Benchmark and Protocol}
\label{sec:protocol}

We evaluate on the 50 target tasks of RoboCasa365 in RoboCasa 1.0.1, which runs on robosuite \citep{zhu2020robosuite} and MuJoCo \citep{todorov2012mujoco}. The tasks form three groups, Atomic-Seen (18 tasks), Composite-Seen (16) and Composite-Unseen (16). The robot is the \code{PandaOmron} mobile manipulator, controlled at 20\,Hz with RoboCasa's 12-dimensional action. Each task's step limit is its official horizon, which is 450 to 1,050 control steps for atomic tasks and 1,200 to 4,350 for composite tasks.

Each episode is built in a kitchen of RoboCasa's pretraining scenes, chosen by the episode's seed. We test on seeds 20--49, which gives 30 test episodes per task and 1,500 in all. Development and validation use seeds 0--19.

Each episode starts with a new simulator and a new conversation. RoboCasa's success check is evaluated after every control step, and the episode ends at the first step at which it holds, or at the step limit. The model is not told the result. Each episode also has a limit on the number of model replies, set by its step limit, and a time limit.

A task's success rate is the share of its 30 episodes that succeeded, a group's score is the mean over its tasks, and the overall score is the mean over all 50 tasks. For $k$ tasks with success rates $p_i$ over $n_i$ episodes we report the 95\% interval $\bar p \pm 1.96\,k^{-1}\big(\sum_i p_i(1-p_i)/n_i\big)^{1/2}$, which treats the episodes of a task as independent trials.

\section{Method}
\label{sec:method}

The agent consists of three parts built on top of an open-source robot interface \citep{gao2026hexashell} (Figure~\ref{fig:overview}). The interface turns the model's code into robot motions and returns what the robot observes. Read distils task knowledge from human demonstrations into text, Act gives the model a task-agnostic prior about the robot's embodiment, and Check monitors the execution of its code through the robot's own proprioceptive signals.

\subsection{Robot interface and colour-only perception}
\label{sec:interface}

We build on an open-source robot interface \citep{gao2026hexashell}, which gives the model's code a \code{robot} object with tools for moving the arm, base and gripper, for finding and measuring objects named in a few words with SAM~3 \citep{carion2025sam3} segmentation and depth, and for reading the robot's state, together with two signals, computed from the robot's own state, that report a blocked motion and an object turning or slipping in the fingers. On top of it we build a colour-only perception layer, so that the agent sees the scene as a robot with ordinary cameras would. The simulator renders neither depth nor segmentation for the agent. Depth is estimated from the left and right images by FoundationStereo \citep{wen2025foundationstereo} with its released weights and carried into the wrist view, and when the hand is empty and an object is measured, the hand moves a few centimetres sideways for a second wrist image, so that the wrist view also has a matched pair. The mask of the robot's own body is drawn from the joint readings and the robot model. The agent thus observes only the colour images of three cameras with their parameters and the robot's own joint, base, hand and gripper state. The interface's own loop, prompts and per-task guidance are replaced by the three parts described next.

\subsection{Read: Demonstration-to-Text Knowledge Distillation}
\label{sec:notes}

In GCWM 1.5, the long-term knowledge base grows from three sources: the scene-level dynamic memory, which records with timestamps where objects are and how they change; the robot's own successes, failures and recoveries; and external knowledge such as expert experience and task specifications. RoboCasa365 builds a new kitchen for every episode and lets an agent learn about the tasks only from its human demonstrations. Neither the memory of a scene nor the agent's own experience can therefore be carried from one episode to the next, and within an episode the agent remembers only what its conversation holds. Read builds the long-term knowledge base from the one source the benchmark allows, treating the human demonstrations of the pretraining tasks as expert experience. It does so once, before evaluation, and the knowledge base stays fixed while the agent is evaluated. No model is trained or fine-tuned. Each demonstration is reduced to its key moments, a language model writes one page of notes per task from them into the knowledge base, and each episode recalls the pages whose instructions best match its own.

\paragraph{Key-moment extraction.} The knowledge base draws only on the \code{pretrain\_human300} dataset, which contains human teleoperation demonstrations of 300 tasks, 65 atomic and 235 composite, including all 34 seen tasks and none of the 16 unseen ones. A demonstration records camera images, robot states and actions at 20\,Hz, so we keep only the moments at which something changes. For each task we take three demonstrations at positions $\mathrm{round}(i\,n/3)$, $i = 0, 1, 2$, in the dataset's list of $n$ episodes, and extract up to 12 key moments from each using its recorded states and actions. These are the start, each opening and closing of the gripper, each switch between driving the base and moving the arm, and the end. Each moment carries one picture stitched from the three cameras, how far the base has travelled and turned since the previous moment, where the hand is relative to the base, and how wide the gripper is open half a second later.

\paragraph{Note writing.} \code{gpt-6.3-astra} (reasoning effort high) turns the key moments of each task into one page of the knowledge base in a single request. The request gives, for each of the three demonstrations, its instruction, the timeline of its key moments and one picture per moment, and it ends with the agent's complete system prompt (Section~\ref{sec:act}), so that the writer expresses what the demonstrator did in the tools and conventions the agent will use. Each page covers the order of the work, where objects and fixtures stand and how this varies between kitchens, how to approach, grasp, carry, place or operate them, what to look at to confirm each step, and what is easy to get wrong. It is written as general advice rather than an account of the recordings, so that it still helps when it is recalled for a related task with other objects or containers. All 300 pages were written automatically, with no simulator episode, success signal or manual edit, and their bodies run from 2,638 to 3,467 characters. Appendix~\ref{app:note} shows one page.

\paragraph{Instruction-indexed recall.} The knowledge base is indexed by language rather than by task identity, which lets knowledge travel between tasks. Each page $p$ is keyed by the set $S_p$ of distinct instructions given with the demonstrations of its task. At the start of an episode with instruction $q$, Read recalls
\begin{equation}
\mathcal{R}(q) = \operatorname*{top\text{-}3}_{p \in \mathcal{K}} \; \max_{s \in S_p} \mathrm{BM25}(q, s),
\label{eq:recall}
\end{equation}
the three pages of the knowledge base $\mathcal{K}$ whose instructions are closest to $q$ \citep{robertson2009bm25}, and adds them to the start of the conversation. Because recall depends only on what the instruction says, it needs no task labels and no training, and an episode can draw on pretraining tasks that share its objects, fixtures or actions, besides or instead of its own. An unseen task is served in exactly the same way, so it inherits the knowledge of the pretraining tasks that resemble it most.

\subsection{Act: Task-Agnostic Embodiment Prior}
\label{sec:act}

Act turns a general-purpose language model into the planner of System 2. In GCWM 1.5, planning is done by a dedicated embodied planning model whose candidate plans an upper-level world model rolls out before one is chosen. In this evaluation the planner is \code{gpt-6.3-astra}, whose parameters we do not train, and Act supplies the embodiment knowledge it lacks as a prior $\mathcal{P}$ shared by all tasks. At turn $t$ the model writes a program
\begin{equation}
c_t \sim \pi_{\mathrm{LM}}\bigl(\cdot \mid \mathcal{P}, \mathcal{R}(q), h_t\bigr),
\label{eq:policy}
\end{equation}
conditioned on the prior, the knowledge recalled by Equation~\eqref{eq:recall} and the conversation so far $h_t$, which holds its earlier programs and the observations they returned. The prior contains nothing specific to a task, so seen and unseen tasks are planned under the same $\mathcal{P}$. It is realised as one system prompt, a fixed episode context and a single manipulation primitive, and it encodes three principles: perception-grounded decisions, verifiable stage decomposition and contact-aware manipulation.

\paragraph{Perception-grounded decisions.} The benchmark ends an episode once the instruction holds and reports nothing else, so the planner must infer its progress from what it observes. Within an episode the conversation is the agent's only memory of the scene, and the prior keeps this memory grounded in measurement. Every coordinate comes from the interface's measurement of an object found in the images rather than from an estimate by eye, and is measured again once anything has moved. Recalled knowledge is treated as a prior over similar kitchens, to be checked against the kitchen in front of the robot. Since the images a program requests return only after the whole program has run, the planner separates looking from acting whenever the outcome of a motion matters.

\paragraph{Verifiable stage decomposition.} In a long task an early mistake spoils every step after it, so the planner divides each task into stages, each ending in a state it can see or measure, such as an object held, a door open far enough or a knob at its new setting. A stage counts as done only when the call's result, a fresh image and, where position matters, a new measurement confirm it, and only then does the next stage begin, much as the GCWM 1.5 planner verifies each milestone before it moves on. When a stage fails, the planner does not repeat the same call from the same place, but backs off, observes and measures again, and changes the one thing that the evidence points to.

\paragraph{Contact-aware manipulation.} A recurring failure during development arose at contact, when an object slipped from the gripper or fell while it was carried. The prior tells the planner that objects are mostly lost between the grasp and the place, has it close the fingers around an object rather than on its top once the descent has reached its target, and gives the number of control steps that common motions take, so that the planner can weigh the steps a stage needs against the steps left. Part of this guidance follows practices described in the prompts released with the interface \citep{gao2026hexashell}. With the hand empty, the planner moves at the default speed, since slower motions would use up the step budget.

\paragraph{Episode context.} Every episode opens the conversation in the same way, so that everything specific to an episode arrives in two places. The first user message gives the instruction, the episode's budgets of control steps, replies and time, the start pose of the base and the hand, and the three start images, which stay in the conversation for the whole episode while later images are removed as it grows. The recalled pages $\mathcal{R}(q)$ follow as a second message. Nothing else about the task enters the conversation, and from then on the planner sees only its own programs and what they return.

\paragraph{Closed-loop primitive for articulated parts.} Doors, lids and knobs need the hand to follow the part's arc while keeping its grip, and when the planner composed such arcs itself, the handle often slid along the fingers and slipped out partway. Act therefore adds one primitive, \code{turn\_part}, which turns a held part about its hinge in arcs of at most $30^\circ$ and reads the finger gap after each. When the gap has narrowed by 3\,mm or more, a sign that the handle is sliding towards the fingertips, or when the handle has slipped out, the primitive releases, backs off, measures the handle where the part now stands, grasps it again and continues, at most twice. Where the arm cannot follow a vertical hinge, it turns the base about the hinge for that arc. Built from the same calls that the planner can make itself, the primitive turns a closed-loop, self-correcting motion into a single line of code.

\subsection{Check: Proprioceptive Execution Monitoring}
\label{sec:check}

Check is the execution-feedback module. In GCWM 1.5, System 1 and System 0 correct deviations in motion from high-frequency proprioceptive and force feedback, and hand control back to System 2 only when the plan itself must change. Here the motions come from the interface's inverse kinematics rather than from a learned action model, so Check provides this feedback at the level of the planner's programs. A program often chains several motions, and a motion that goes wrong early can leave the rest of the program acting on a scene that no longer matches the plan. The interface raises an exception when a held object slips out or a motion cannot be executed, but a motion that ends blocked or short of its target, or a held object that turns in the fingers, is only reported in the call's result, and the program carries on. Check closes this gap by monitoring every robot call while the program runs, using only the robot's own proprioceptive signals.

\paragraph{Proprioceptive halting.} A program $c_t$ executes as a sequence of robot calls $a_1, \dots, a_K$. After each motion or gripper call, Check evaluates a deviation signal $\sigma(a_k, s_k)$ on the robot state $s_k$ that the call leaves, and the program stops at the first call that deviates,
\begin{equation}
k^\ast = \min\{\, k : \sigma(a_k, s_k) = 1 \,\},
\label{eq:halt}
\end{equation}
or runs to the end when none does. The signal fires when the finger gap of a held object changes, when something held slips out, when a motion of the arm or base ends blocked or short of its target, or when \code{turn\_part} stops before turning the whole angle, and it is computed from joint positions and commands alone (Section~\ref{sec:interface}). The observation $o_t$ returned to the planner then states which call deviated, what happened and the measured numbers, notes that the rest of the program did not run and used no steps, and adds a fresh wrist image taken right after the call, so that the planner sees the outcome before it replans. Check blocks no later call and leaves the recovery to the planner.

\paragraph{Implementation.}
\label{sec:model}
The planner is \code{gpt-6.3-astra} with reasoning effort \code{xhigh} and at most 8,192 output tokens per reply, called through an OpenAI-compatible Responses API. In every turn it calls one of two tools, \code{python}, which runs a program in a persistent Python session holding the \code{robot} object and returns the observation $o_t$, or \code{finish}, which ends the episode. Each observation also reports the replies and steps used and left, and the conversation keeps the three start images and a window of the most recent later ones.

\section{Results}
\label{sec:results}

\subsection{Test run}
\label{sec:test-run}

\begin{table}[t]
\centering
\small
\caption{Scores on the test seeds, 30 episodes per task.}
\label{tab:main}
\begin{tabular}{@{}lrrrr@{}}
\toprule
Group & Tasks & Successful episodes & Score (\%) & 95\% interval (\%) \\
\midrule
Atomic-Seen & 18 & 509 / 540 & 94.26 & 92.58--95.94 \\
Composite-Seen & 16 & 441 / 480 & 91.88 & 89.76--93.99 \\
Composite-Unseen & 16 & 448 / 480 & 93.33 & 91.18--95.49 \\
\midrule
Overall & 50 & 1,398 / 1,500 & 93.20 & 92.06--94.34 \\
\bottomrule
\end{tabular}
\end{table}

\begin{figure}[t]
\centering
\includegraphics[width=\linewidth]{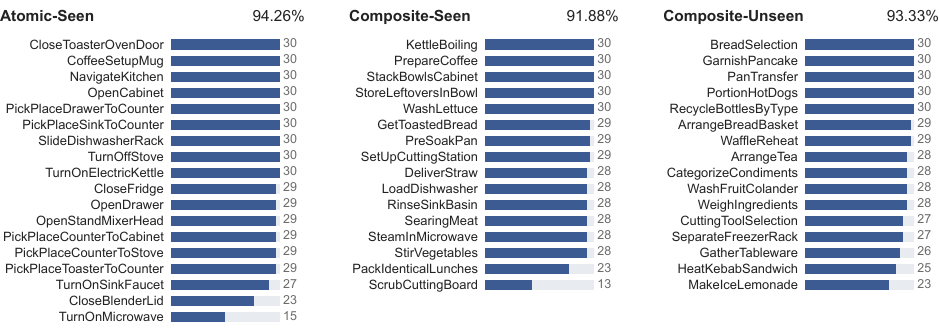}
\caption{Successful episodes out of 30 for each task, grouped as on the leaderboard and sorted within each group. The score of each group is given beside its name.}
\label{fig:per-task}
\end{figure}

Table~\ref{tab:main} and Figure~\ref{fig:per-task} give the per-task results of our leaderboard entry. Of the 1,500 test episodes, 1,398 succeeded, and most tasks succeeded in nearly every episode, 40 of the 50 in at least 28 of their 30 episodes and 19 in all 30. The unseen group, whose tasks have no demonstrations, scored 93.33\%, close to the 94.26\% of Atomic-Seen and above the 91.88\% of Composite-Seen, so tasks without demonstrations are solved as reliably as tasks with them. These are the scores listed on the leaderboard, where the highest agentic entry from other teams stands at 77.1\% and the highest trained policy at 69.2\% \citep{robocasa2026leaderboard}.

An episode took 7.2 minutes on average in Atomic-Seen and 14.6 and 17.7 minutes in the two composite groups, and the whole test run took about nine hours on four A100 GPUs.

\subsection{Contribution of each module}
\label{sec:development}

\begin{table}[t]
\centering
\small
\caption{Development checks on the 34 seen tasks at validation seeds, one episode per task and seed. Rows 1--4 are early checks, and in row 3 the arm with \code{turn\_part} also keeps fewer images.}
\label{tab:development}
\begin{tabularx}{\linewidth}{@{}l>{\raggedright\arraybackslash}p{4.4cm}>{\raggedright\arraybackslash}X@{}}
\toprule
Part & Episodes & Result \\
\midrule
1 Read & 34 seen tasks, seed 12 & with notes 29; own page removed 27; no notes 22 \\
2 Check and contact guidance & 34 seen tasks, seeds 16--17 (68) & with 60; without 57 \\
3 \code{turn\_part} & 5 seen tasks that turn a door, lid or knob, seeds 16--17 (10) & with 9; without 7 \\
4 Default speed & 15 chosen seen episodes, seeds 16--19 & arm steps at slow speed with an empty hand: 2,506 with, 5,303 without \\
\bottomrule
\end{tabularx}
\end{table}

Table~\ref{tab:development} collects the checks that guided the design, all made on validation seeds of the 34 seen tasks, on which every setting of the agent was decided.

Long-term knowledge gave the clearest gain. In an early validation check on seed 12, with all else unchanged, the knowledge base raised the number of successful seen tasks from 22 to 29 of 34 (row~1). Recall placed each task's own page first in 33 of the 34 episodes, and when each task's own page was removed from the knowledge base, so that only pages of other pretraining tasks could be recalled, 27 still succeeded. Most of the gain thus survives without a task's own demonstrations, which is exactly the situation of every unseen task.

Act and Check were shaped by failures that recur across tasks rather than belong to any one of them, so every change names no task and serves all 50. The most common was a dropped object, which ended 84 of 390 grasps in seen-task validation episodes. Execution feedback, together with the contact-aware guidance and higher reply limits, raised success from 57 to 60 of 68 episodes (row~2). On doors, lids and knobs, whose handles slid out of the fingers partway through a turn, the closed-loop primitive raised success from 7 to 9 of 10 episodes (row~3). A less visible failure was slow motion, and moving an empty hand at the default speed more than halved the arm steps spent at slow speed (row~4).

\section{Conclusion}
\label{sec:conclusion}

This report shows that a code-writing robot agent can take its task knowledge from human demonstrations instead of from its own practice in the simulator. Distilled once into a long-term knowledge base and recalled by instruction alone, the demonstrations supply that knowledge without simulator practice, success labels or manual editing, and the same recall serves the unseen tasks, which scored close to the seen ones. Together with a task-agnostic embodiment prior and proprioceptive execution feedback, this puts TermiAgent-RSI at the top of the RoboCasa365 leaderboard.

TermiAgent-RSI uses four modules of GCWM 1.5, and the rest of the system points to the next steps. Most of the episodes that the agent still fails end with its budget used up, and the upper-level world model and multi-worldline search of System 2 are designed to choose a plan before acting, so that fewer steps are spent recovering after a slip. The scene-level dynamic memory will let the agent keep track of where objects are across longer stretches of work than one episode. The knowledge base is also the first step of the recursive self-improvement after which TermiAgent-RSI is named. Here it is written from human demonstrations, and the next step is to write the robot's own successes and failures into it as well, with each update released only after independent evaluation. Finally, the agent already sees only colour images, estimates depth from them and draws its own mask from the joint readings, so its inputs are close to those of a real robot, and running it on one is a natural next step.

\begingroup
\renewcommand{\emph}[1]{#1}
\setlength{\bibsep}{2pt plus 1pt}
\bibliographystyle{plainnat}
\bibliography{references}

@inproceedings{nasiriany2024robocasa,
  title     = {{RoboCasa}: Large-Scale Simulation of Everyday Tasks for Generalist Robots},
  author    = {Nasiriany, Soroush and Maddukuri, Abhiram and Zhang, Lance and Parikh, Adeet and Lo, Aaron and Joshi, Abhishek and Mandlekar, Ajay and Zhu, Yuke},
  booktitle = {Robotics: Science and Systems (RSS)},
  year      = {2024},
  note      = {arXiv:2406.02523}
}

@inproceedings{nasiriany2026robocasa365,
  title     = {{RoboCasa365}: A Large-Scale Simulation Framework for Training and Benchmarking Generalist Robots},
  author    = {Nasiriany, Soroush and Nasiriany, Sepehr and Maddukuri, Abhiram and Zhu, Yuke},
  booktitle = {International Conference on Learning Representations (ICLR)},
  year      = {2026},
  note      = {arXiv:2603.04356}
}

@inproceedings{wen2025foundationstereo,
  title     = {{FoundationStereo}: Zero-Shot Stereo Matching},
  author    = {Wen, Bowen and Trepte, Matthew and Aribido, Joseph and Kautz, Jan and Gallo, Orazio and Birchfield, Stan},
  booktitle = {Proceedings of the IEEE/CVF Conference on Computer Vision and Pattern Recognition (CVPR)},
  pages     = {5249--5260},
  year      = {2025}
}

@misc{robocasa2026leaderboard,
  title        = {{RoboCasa365} Leaderboard},
  author       = {{RoboCasa Team}},
  howpublished = {\url{https://robocasa.ai/leaderboard.html} and \url{https://github.com/robocasa-benchmark/leaderboard}},
  year         = {2026},
  note         = {Accessed 26 December 2026}
}

@article{zhu2020robosuite,
  title   = {robosuite: A Modular Simulation Framework and Benchmark for Robot Learning},
  author  = {Zhu, Yuke and Wong, Josiah and Mandlekar, Ajay and Mart{\'\i}n-Mart{\'\i}n, Roberto and Joshi, Abhishek and Lin, Kevin and Maddukuri, Abhiram and Nasiriany, Soroush and Zhu, Yifeng},
  journal = {arXiv preprint arXiv:2009.12293},
  year    = {2020}
}

@inproceedings{todorov2012mujoco,
  title     = {{MuJoCo}: A Physics Engine for Model-Based Control},
  author    = {Todorov, Emanuel and Erez, Tom and Tassa, Yuval},
  booktitle = {IEEE/RSJ International Conference on Intelligent Robots and Systems (IROS)},
  pages     = {5026--5033},
  year      = {2012},
  doi       = {10.1109/IROS.2012.6386109}
}

@article{gao2026hexashell,
  title   = {{HexaShell}: A Universal Harness for Robot Coding Agents in Simulation and the Real World},
  author  = {Gao, Hongcheng and Zeng, Jianshu and Zhou, Alex and Ge, Shijia and Shangguan, Xuan and Wang, Yazhe and Wan, Yexing and Zheng, Zelin and others},
  journal = {arXiv preprint arXiv:2610.23479},
  year    = {2026},
  note    = {Version 3}
}

@article{carion2025sam3,
  title   = {{SAM} 3: Segment Anything with Concepts},
  author  = {Carion, Nicolas and Gustafson, Laura and Hu, Yuan-Ting and Debnath, Shoubhik and Hu, Ronghang and Suris, Didac and Ryali, Chaitanya and Alwala, Kalyan Vasudev and others},
  journal = {arXiv preprint arXiv:2511.16719},
  year    = {2025}
}

@article{robertson2009bm25,
  title   = {The Probabilistic Relevance Framework: {BM25} and Beyond},
  author  = {Robertson, Stephen and Zaragoza, Hugo},
  journal = {Foundations and Trends in Information Retrieval},
  year    = {2009},
  doi     = {10.1561/1500000019}
}

@inproceedings{liang2023code,
  title     = {Code as Policies: Language Model Programs for Embodied Control},
  author    = {Liang, Jacky and Huang, Wenlong and Xia, Fei and Xu, Peng and Hausman, Karol and Ichter, Brian and Florence, Pete and Zeng, Andy},
  booktitle = {IEEE International Conference on Robotics and Automation (ICRA)},
  pages     = {9493--9500},
  year      = {2023}
}

@inproceedings{singh2023progprompt,
  title     = {{ProgPrompt}: Generating Situated Robot Task Plans using Large Language Models},
  author    = {Singh, Ishika and Blukis, Valts and Mousavian, Arsalan and Goyal, Ankit and Xu, Danfei and Tremblay, Jonathan and Fox, Dieter and Thomason, Jesse and Garg, Animesh},
  booktitle = {IEEE International Conference on Robotics and Automation (ICRA)},
  pages     = {11523--11530},
  year      = {2023}
}

@inproceedings{huang2023voxposer,
  title     = {{VoxPoser}: Composable {3D} Value Maps for Robotic Manipulation with Language Models},
  author    = {Huang, Wenlong and Wang, Chen and Zhang, Ruohan and Li, Yunzhu and Wu, Jiajun and Fei-Fei, Li},
  booktitle = {Conference on Robot Learning (CoRL)},
  year      = {2023},
  note      = {arXiv:2307.05973}
}

@inproceedings{huang2022innermonologue,
  title     = {Inner Monologue: Embodied Reasoning through Planning with Language Models},
  author    = {Huang, Wenlong and Xia, Fei and Xiao, Ted and Chan, Harris and Liang, Jacky and Florence, Pete and Zeng, Andy and Tompson, Jonathan and Mordatch, Igor and Chebotar, Yevgen and Sermanet, Pierre and Brown, Noah and Jackson, Tomas and Luu, Linda and Levine, Sergey and Hausman, Karol and Ichter, Brian},
  booktitle = {Proceedings of The 6th Conference on Robot Learning},
  series    = {Proceedings of Machine Learning Research},
  volume    = {205},
  pages     = {1769--1782},
  year      = {2023},
  note      = {arXiv:2207.05608}
}

@inproceedings{ahn2022saycan,
  title     = {Do As {I} Can, Not As {I} Say: Grounding Language in Robotic Affordances},
  author    = {Ahn, Michael and Brohan, Anthony and Brown, Noah and Chebotar, Yevgen and Cortes, Omar and David, Byron and Finn, Chelsea and Fu, Chuyuan and others},
  booktitle = {Conference on Robot Learning (CoRL)},
  year      = {2022},
  note      = {arXiv:2204.01691}
}

@article{wang2023voyager,
  title   = {Voyager: An Open-Ended Embodied Agent with Large Language Models},
  author  = {Wang, Guanzhi and Xie, Yuqi and Jiang, Yunfan and Mandlekar, Ajay and Xiao, Chaowei and Zhu, Yuke and Fan, Linxi and Anandkumar, Anima},
  journal = {Transactions on Machine Learning Research},
  year    = {2024},
  note    = {arXiv:2305.16291}
}

@inproceedings{shinn2023reflexion,
  title     = {Reflexion: Language Agents with Verbal Reinforcement Learning},
  author    = {Shinn, Noah and Cassano, Federico and Berman, Edward and Gopinath, Ashwin and Narasimhan, Karthik and Yao, Shunyu},
  booktitle = {Advances in Neural Information Processing Systems (NeurIPS)},
  volume    = {36},
  year      = {2023}
}

@inproceedings{zhao2024expel,
  title     = {{ExpeL}: {LLM} Agents Are Experiential Learners},
  author    = {Zhao, Andrew and Huang, Daniel and Xu, Quentin and Lin, Matthieu and Liu, Yong-Jin and Huang, Gao},
  booktitle = {AAAI Conference on Artificial Intelligence},
  year      = {2024},
  note      = {arXiv:2308.10144}
}

@inproceedings{lewis2020rag,
  title     = {Retrieval-Augmented Generation for Knowledge-Intensive {NLP} Tasks},
  author    = {Lewis, Patrick and Perez, Ethan and Piktus, Aleksandra and Petroni, Fabio and Karpukhin, Vladimir and Goyal, Naman and K{\"u}ttler, Heinrich and Lewis, Mike and others},
  booktitle = {Advances in Neural Information Processing Systems (NeurIPS)},
  year      = {2020},
  note      = {arXiv:2005.11401}
}

@inproceedings{wang2023demo2code,
  title     = {{Demo2Code}: From Summarizing Demonstrations to Synthesizing Code via Extended Chain-of-Thought},
  author    = {Wang, Huaxiaoyue and Gonzalez-Pumariega, Gonzalo and Sharma, Yash and Choudhury, Sanjiban},
  booktitle = {Advances in Neural Information Processing Systems (NeurIPS)},
  year      = {2023},
  note      = {arXiv:2305.16744}
}

@inproceedings{zha2024droc,
  title     = {Distilling and Retrieving Generalizable Knowledge for Robot Manipulation via Language Corrections},
  author    = {Zha, Lihan and Cui, Yuchen and Lin, Li-Heng and Kwon, Minae and Gonzalez Arenas, Montserrat and Zeng, Andy and Xia, Fei and Sadigh, Dorsa},
  booktitle = {IEEE International Conference on Robotics and Automation (ICRA)},
  pages     = {15172--15179},
  year      = {2024}
}

@article{black2025pi05,
  title   = {$\pi_{0.5}$: a Vision-Language-Action Model with Open-World Generalization},
  author  = {{Physical Intelligence} and Black, Kevin and Brown, Noah and Darpinian, James and Dhabalia, Karan and Driess, Danny and Esmail, Adnan and Equi, Michael and others},
  journal = {arXiv preprint arXiv:2504.16054},
  year    = {2025}
}

@article{nvidia2025gr00t,
  title   = {{GR00T} {N1}: An Open Foundation Model for Generalist Humanoid Robots},
  author  = {{NVIDIA} and Bjorck, Johan and Casta{\~n}eda, Fernando and Cherniadev, Nikita and Da, Xingye and Ding, Runyu and Fan, Linxi and others},
  journal = {arXiv preprint arXiv:2503.14734},
  year    = {2025}
}

@article{pieri2026plami,
  title   = {{PLAMI}: Efficient Robot Agents for Long-Horizon Manipulation},
  author  = {Pieri, Sara and Pacaud, Paul and Sivic, Josef and Chen, Shizhe and Schmid, Cordelia},
  journal = {arXiv preprint arXiv:2612.19034},
  year    = {2026}
}

@article{wei2026scale,
  title   = {Scale and Selection: What Makes Automatic Harness Evolution Work for Visual-Interface Robot Agents},
  author  = {Wei, Zhijie and Tan, Ferris and Wang, Jinghui and Zhou, Hao},
  journal = {arXiv preprint arXiv:2609.39304},
  year    = {2026}
}
\endgroup

\clearpage
\appendix
\section{Results by Task}
\label{app:per-task}

\begin{table}[!h]
\centering
\footnotesize
\renewcommand{\arraystretch}{0.92}
\caption{Successful episodes out of 30 for each task on the test seeds.}
\label{tab:per-task}
\begin{tabular}{@{}lr@{}}
\toprule
Task & Successful episodes \\
\midrule
\multicolumn{2}{l}{\textbf{Atomic-Seen}} \\
\texttt{CloseBlenderLid} & 23 \\
\texttt{CloseFridge} & 29 \\
\texttt{CloseToasterOvenDoor} & 30 \\
\texttt{CoffeeSetupMug} & 30 \\
\texttt{NavigateKitchen} & 30 \\
\texttt{OpenCabinet} & 30 \\
\texttt{OpenDrawer} & 29 \\
\texttt{OpenStandMixerHead} & 29 \\
\texttt{PickPlaceCounterToCabinet} & 29 \\
\texttt{PickPlaceCounterToStove} & 29 \\
\texttt{PickPlaceDrawerToCounter} & 30 \\
\texttt{PickPlaceSinkToCounter} & 30 \\
\texttt{PickPlaceToasterToCounter} & 29 \\
\texttt{SlideDishwasherRack} & 30 \\
\texttt{TurnOffStove} & 30 \\
\texttt{TurnOnElectricKettle} & 30 \\
\texttt{TurnOnMicrowave} & 15 \\
\texttt{TurnOnSinkFaucet} & 27 \\
\midrule
\multicolumn{2}{l}{\textbf{Composite-Seen}} \\
\texttt{DeliverStraw} & 28 \\
\texttt{GetToastedBread} & 29 \\
\texttt{KettleBoiling} & 30 \\
\texttt{LoadDishwasher} & 28 \\
\texttt{PackIdenticalLunches} & 23 \\
\texttt{PreSoakPan} & 29 \\
\texttt{PrepareCoffee} & 30 \\
\texttt{RinseSinkBasin} & 28 \\
\texttt{ScrubCuttingBoard} & 13 \\
\texttt{SearingMeat} & 28 \\
\texttt{SetUpCuttingStation} & 29 \\
\texttt{StackBowlsCabinet} & 30 \\
\texttt{SteamInMicrowave} & 28 \\
\texttt{StirVegetables} & 28 \\
\texttt{StoreLeftoversInBowl} & 30 \\
\texttt{WashLettuce} & 30 \\
\midrule
\multicolumn{2}{l}{\textbf{Composite-Unseen}} \\
\texttt{ArrangeBreadBasket} & 29 \\
\texttt{ArrangeTea} & 28 \\
\texttt{BreadSelection} & 30 \\
\texttt{CategorizeCondiments} & 28 \\
\texttt{CuttingToolSelection} & 27 \\
\texttt{GarnishPancake} & 30 \\
\texttt{GatherTableware} & 26 \\
\texttt{HeatKebabSandwich} & 25 \\
\texttt{MakeIceLemonade} & 23 \\
\texttt{PanTransfer} & 30 \\
\texttt{PortionHotDogs} & 30 \\
\texttt{RecycleBottlesByType} & 30 \\
\texttt{SeparateFreezerRack} & 27 \\
\texttt{WaffleReheat} & 29 \\
\texttt{WashFruitColander} & 28 \\
\texttt{WeighIngredients} & 28 \\
\bottomrule
\end{tabular}

\end{table}

\clearpage

\section{An Example Page of the Knowledge Base}
\label{app:note}

The body of the page below, for the pretraining task \code{StackBowlsCabinet}, is shown as the agent receives it. It was written from demonstrations 0, 34 and 69 of that task, whose instruction is ``Pick up the bowls on the counter and stack them on top of one another in the open cabinet. Place the smaller bowl on top of the larger bowl.''

\begin{lstlisting}
Goal and order
- Leave both bowls upright on the same cabinet shelf, with the smaller one nested inside the larger one. Leave the cabinet open.
- If the bowls fit together well, nest them on the counter first, then lift the pair by the larger bowl. This saves a trip and avoids reaching down into a bowl inside the cabinet.
- If the stack looks unstable or the smaller bowl blocks the larger rim, put the larger bowl on the shelf first. Then bring the smaller one up separately and lower it into the larger one.

Survey the work area
- Look ahead at the counter and the open wall cabinet directly above it. The starting base position often reaches both bowls and the lower shelf without driving or turning. Check that the door is clear of the arm's path.
- The bowls may be side by side or one behind the other, slightly left or right of centre. Either size can be nearer. Compare measured rim diameters, not colour or apparent size in the picture. Check both shoulder views and the wrist view for a hidden bowl.
- Use find and measure on each bowl separately. Measure the counter, shelf surface, front edge and side walls too. Pick a clear spot far enough inside to support the whole bottom bowl, with room above for the hand and stack.
- Rough guide only: counter grasps were 0.29–0.62 m forward, within 0.18 m of centre and 0.26–0.31 m high. Shelf releases were about 0.43–0.47 m forward and 0.73–0.82 m high. These are finger positions, not bowl centres or shelf heights. Measure afresh.

Grasp and nest
- Use the rim pick on the chosen bowl. Approach the near rim diagonally from above, with one finger inside and one outside. Pinch one wall, not the whole diameter. If reach is unsuitable, follow the pick result's advice to reposition the base.
- Check holding and the wrist and shoulder pictures after lifting. A typical pinch leaves a gap of about 1.4–2.7 cm; near zero suggests a miss. If missed, back off, locate the rim again and check finger clearance.
- Keep the hand angles unchanged so the bowl stays level. The fingers are off centre: use the pick's centre and pinch positions to work out how far the bowl centre lies beyond the fingers. Move the bowl centre, not the fingers, over the receiving bowl.
- Clear the larger rim before moving across. Lower the smaller bowl centrally, open with a separate gripper call, then lift clear. Check it has settled inside rather than balancing on one edge. Measure again. For the pair, use outer=True on the rim pick to grasp the bottom bowl. Verify both rise together.

Carry and place
- Lift in front of the cabinet until the bowl bottom clears the shelf lip, then move inward at moderate speed. Watch the open door, shelf above and back wall. Avoid a diagonal path through the shelf edge.
- Lower until the bottom is just above its support. For a separate second trip, aim over the newly measured larger bowl and allow extra height to clear its rim. Release only after reaching the target. Raise the fingers clear of the rim before withdrawing.
- Check from a shoulder view that the larger bowl rests fully on the shelf, the smaller one sits inside it and neither is still held.
\end{lstlisting}

\end{document}